\documentclass[letterpaper]{article}
\usepackage[preprint]{aaai2027}
\usepackage[hyphens]{url}
\usepackage{graphicx}
\usepackage{natbib}
\usepackage{caption} 
\usepackage{algorithm}
\usepackage{algorithmic}
\usepackage{amsmath, amssymb, bm}
\usepackage{booktabs}
\usepackage{multirow}
\usepackage{xcolor}

\newcommand{\method}{RESCUE}
\newcommand{\methodlong}{Recycling Execution-Screened Certified Unsuccessful Episodes}

\title{Rescuing Zero-Gradient Groups in Agent Reinforcement Learning\\through Execution-Certified Hindsight Relabeling}
\author{
    Xiaotang Shang, Hongbo Wang\corresponding, Yuanhao Li, Shaochen Lin
}
\affiliations{
    State Key Laboratory of Networking and Switching Technology\\
    Beijing University of Posts and Telecommunications, Beijing 100876, China\\
    xiaotangshang@bupt.edu.cn, hbwang@bupt.edu.cn, yuanhao.li@uq.net.au, linshaochen@bupt.edu.cn
}

\begin{document}

\maketitle

\begin{abstract}
In reinforcement learning for software-engineering agents, much of the cost produces no learning signal. Each repository-level rollout takes minutes of sandboxed execution, 60\% to 80\% fail under binary rewards, and under group-relative policy optimization a task whose rollouts all fail yields zero gradient. We present \method{}, short for \methodlong{}, which recycles a failed rollout into positive training data only when execution shows its patch achieved behavior that transfers beyond the originating implementation. \method{} reuses per-test results already computed for reward, requires a separate implementation to reproduce the behavioral change, screens out tests that merely restate the original diff, and back-translates the certified behavior into a synthetic issue with a fail-to-pass test. The resulting issue and trajectory train a separate hindsight channel that screens mismatched pairs and decays stale ones, leaving on-policy GRPO unchanged. We train Qwen2.5-Coder-7B and 14B on SWE-Gym and R2E-Gym and evaluate on a repository-disjoint SWE-bench Verified subset. At a matched rollout budget, \method{} raises 7B resolution from 14.1\% to 18.2\%, ahead of reward-shaping, replay, task-generation, and hindsight-SFT baselines, the strongest of which reaches 16.9\%, and reaches the discard baseline's final performance with 0.61$\times$ the rollouts, or 0.70$\times$ once certification-execution overhead is charged pro rata. Removing certification inflates patch size and doubles regressions.
\end{abstract}

\section{Introduction}

Reinforcement learning with verifiable rewards has become a standard post-training approach for software-engineering agents. A policy edits a real repository in a sandbox and receives a binary reward from its test suite \citep{wei2025swerl, pan2025swegym, luo2025deepswe, cao2026qwen3coder}. The approach is expensive, each rollout occupying a container for minutes while policies in the trainable regime succeed on 20\% to 40\% of attempts. Group-relative policy optimization, or GRPO \citep{shao2024deepseekmath}, computes advantages \emph{within} a group of $K$ rollouts for the same task. If all $K$ fail, every advantage is zero and the task contributes no gradient. This case is common on difficult task distributions \citep{prakash2025zero, wang2026beyond}, and most work treats the discarded portion as a fixed cost.

A failed rollout can contain useful behavior under the wrong task label, since an agent often accomplishes something the task reward cannot capture. A patch may resolve a strict subset of the failing tests, correctly fix a neighboring defect found during localization, or produce a behaviorally sound but incomplete repair, each earning zero under a binary reward tied to one issue's test set. In goal-conditioned robotics, hindsight experience replay, or HER \citep{andrychowicz2017hindsight}, showed that such near misses become supervision once the goal is relabeled to what the trajectory achieved, an idea later generalized as \emph{data relabeling} \citep{ghosh2021gcsl}. Repository-level code introduces a difficulty absent when the goal is a position in space. \emph{Any} diff can be described as fixing an issue that simply restates its own effect. Relabeling targets generated from the trajectory itself can therefore be circular, teaching the policy that an arbitrary edit constitutes a fix.

Recovering this signal traps existing approaches between two constraints. Reward densification keeps the original task, so a group whose members are all genuinely wrong for it stays uninformative. Judgment-based relabeling changes the task but rests on an oracle that the trajectory's own description can persuade. The open question is how to change the task conditioning without giving up executable reward semantics. \method{} answers with three commitments that mirror its pipeline. First, \emph{certification is grounded in execution, not judgment}. A failed rollout is recycled only when test execution, seeded by the per-test results already computed for reward, certifies a patch-independent behavioral change, and the candidate test must pass under at least one \emph{independent} solution, the gold patch or a patch from a separate model. Second, \emph{certified behavior is back-translated into a task}. A synthetic issue is generated from the behavioral evidence alone, with patch text excluded, and inherits the certified test as its fail-to-pass criterion. Third, \emph{relabeled data enters training through an objective appropriate for its provenance}. An earlier policy generated the recycled trajectory under a different prompt, so treating it as an on-policy GRPO positive is statistically unsound, and a size-one group has zero within-group advantage. \method{} instead interleaves a capped-likelihood hindsight-RFT channel \citep{yuan2023scaling} with unmodified on-policy GRPO, rejecting incoherent pairs with an explicit \emph{task-match gate} and decaying stale ones with a capped likelihood ratio. Reusing the outcomes already computed for reward makes triage free, and only surviving candidates require certification executions, about 15\% of the policy-rollout count for an end-to-end cost increase of 18.2\%.

We evaluate \method{} by training Qwen2.5-Coder-7B and 14B agents on SWE-Gym \citep{pan2025swegym} and R2E-Gym \citep{jain2025r2egym}, then testing them on a repository-disjoint SWE-bench Verified subset.\footnote{Upon publication, we will release the autopsy pipeline, certification gates, and accounting schema.} The full pipeline recycles 11.7\% of failed rollouts, rescues 23.5\% of all-fail groups, and lifts held-out resolution from 14.1\% to 18.2\% for 7B and 21.4\% to 24.8\% for 14B at a matched rollout budget, outperforming partial-credit, replay, self-play, and hindsight-SFT baselines while reaching discard's final performance with 0.61$\times$ its rollouts, and a difficulty-matched control recovers about half the gain, the remainder tracking the policy's own certified failures.

This work makes three contributions.
\begin{itemize}
\item We identify and quantify the \emph{wasted-rollout problem} in repository-level agent RL, where most environment cost produces zero gradient under binary rewards with group-relative advantages.
\item We propose \method{}, which converts a policy's \emph{own failed rollouts} into execution-certified positive training data via hindsight task relabeling. Its independent-solution certificate addresses the tautology loophole inherent to code relabeling, and its coherence-gated hindsight-RFT channel performs on par with a statistically pure fresh-sampling variant that needs 30\% more rollouts.
\item We provide a four-axis cost accounting with an equal-total-cost control against the strongest alternative uses of failure signal.
\end{itemize}

\section{Related Work}

\paragraph{RL for software-engineering agents.}
SWE-bench \citep{jimenez2024swebench} motivated executable training environments such as SWE-Gym and R2E-Gym \citep{pan2025swegym, jain2025r2egym}. SWE-smith scales synthetic bug injection \citep{yang2025swesmith}, while SWE-RL substitutes similarity rewards for execution \citep{wei2025swerl}. DeepSWE, SWE-Dev, Skywork-SWE, Kimi-Dev, and Qwen3-Coder scale executable-reward RL to strong open models \citep{luo2025deepswe, wang2025swedev, zeng2025skywork, yang2025kimidev, cao2026qwen3coder}. While inference-time frameworks curb trajectory cost and side effects via adaptive thought control, active probing, and consequence-aware execution \citep{li2026adroit, li2026aimcot, zhang2026casel}, RL post-training still discards failed rollouts after scoring or retains them only as negative-advantage group members, and rejection-sampling pipelines \citep{yuan2023scaling, zelikman2022star} drop them entirely. \method{} instead reuses failed rollouts that these training methods already generate.

\paragraph{Densifying failure signal without changing the task.}
One family of methods reshapes rewards on the \emph{original} task. Examples include partial credit from fractional test passes \citep{wang2026beyond}, compilation-aware and semantics-aware shaping \citep{li2026signal}, retrospective credit over self-correction trees \citep{ekbote2025murphy}, correction-oriented objectives \citep{ren2026learning}, privileged process supervision distilled from gold patches \citep{ma2026patches}, and process reward models for SWE agents \citep{han2026swetrace}. These methods rescore the same trajectory but cannot rescue a group whose members are all genuinely wrong for the given task. When partial scores are uniformly low, group-relative advantages remain near zero \citep{wang2026beyond}. A second response resamples the regime away, as in DAPO's dynamic sampling \citep{yu2025dapo}, spending extra rollouts to avoid zero-gradient groups rather than recovering signal from them, a baseline and a combination we evaluate in \S\ref{sec:results}. Another family replays past high-advantage samples \citep{yoo2026rollout}, reusing old \emph{successes} without creating positive examples from failures. \method{} differs from both families because it changes the \emph{task conditioning}. It extracts from an all-fail group a near miss that succeeds on a certified alternative task.

\paragraph{Generating tasks from failures.}
Self-Play SWE-RL \citep{wei2025selfplay} recycles the code states left by failed repairs into progressively harder \emph{future} bugs for a self-play curriculum. RODS and PROPEL synthesize capability-frontier task variants \citep{fang2026rods, wolf2026breaking}. These methods use failures to modify subsequent task distributions, while the failed trajectory itself continues to receive zero or negative reward. \method{} instead relabels a realized trajectory as the solution that it already provides. The two approaches are orthogonal, and we evaluate their combination in \S\ref{sec:results}.

\paragraph{Hindsight relabeling for LLM agents.}
HER \citep{andrychowicz2017hindsight} established goal relabeling under off-policy value learning, where stale trajectories remain usable. Generalized Hindsight converts low-reward trajectories into pseudo-demonstrations for tasks they suit better \citep{li2020generalized}, and GCSL iterates relabeling with supervised imitation \citep{ghosh2021gcsl}. These studies target spatial navigation \citep{chu2026collision} or parametric task families rather than open-ended repository defects, as does HER applied to goal-conditioned text worlds \citep{gaven2024sacglam}. For LLM agents, ECHO rewrites failures at the prompting level, HERO distills hindsight reflections through SFT, and AgentHER relabels failed web and tool trajectories offline through LLM-judge consensus into SFT or DPO data \citep{hu2025hindsight, liu2026hero, ding2026agenther}. AgentHER is the closest prior work. \method{} differs in running relabeling \emph{inside} the on-policy training loop, in using \emph{executable repository-level validation} with an independent-solution certificate rather than model judgment, and in targeting repository-scale SWE, where a synthesized issue must not merely restate the originating patch. Stepwise reasoning studies similarly treat candidate steps as pending claims gated on actionable evidence-sufficiency checks to suppress cumulative hallucination \citep{li2026savecot}; in repository-level code, execution supplies that gate. SWE-Next validated back-translating issues from execution artifacts for offline dataset construction \citep{liang2026swenext}, and \method{} points the same machinery at the policy's own failures.

\section{The Wasted-Rollout Problem}
\label{sec:problem}

Let $\mathcal{T}$ be a distribution of repository tasks $q = (\text{issue}, R_{\text{base}}, T_{\text{f2p}}, T_{\text{p2p}})$, where $T_{\text{f2p}}$ are fail-to-pass tests defining success and $T_{\text{p2p}}$ are regression tests. A policy $\pi_\theta$ produces a multi-turn trajectory $o$ ending in a patch $d(o)$, rewarded $r(o \mid q) = \mathbf{1}[\text{all } T_{\text{f2p}} \text{ pass} \wedge \text{all } T_{\text{p2p}} \text{ pass on } R_{\text{base}}+d]$. GRPO samples $K$ rollouts $\{o_i\}$ per task and assigns advantages $A_i = (r_i - \bar r)/\sigma_r$ normalized within the group, with the standard convention $A_i \equiv 0$ when $\sigma_r = 0$.

Two observations define the problem. \textbf{O1. Zero-gradient groups.} If $r_i = 0$ for all $i$ in an \emph{all-fail} group, then $A_i \equiv 0$ and the task contributes no reward-driven update after consuming $K$ full rollouts. With per-task success probability $p$, the all-fail probability is $(1-p)^K$. Heavy-tailed difficulty lets an aggregate success rate between 20\% and 40\% coexist with many near-zero-$p$ tasks, so the all-fail fraction reaches 54.8\% early in training in \S\ref{sec:mechanism}. Reward densification alone does not recover this regime \citep{prakash2025zero, wang2026beyond}. \textbf{O2. Failures contain recoverable skill.} A failed patch may flip a strict subset of $T_{\text{f2p}}$ or repair an adjacent defect while earning $r=0$. In our autopsies, 39\%\ of failed rollouts produce a verifiable behavioral change, amounting to 48\% of cleanly applied patches.

The wasted-rollout problem is to convert the large all-fail share of the budget into sound training signal without weakening the reward semantics that make executable RL trustworthy.

\begin{figure*}[t]
\centering
\includegraphics[width=\textwidth]{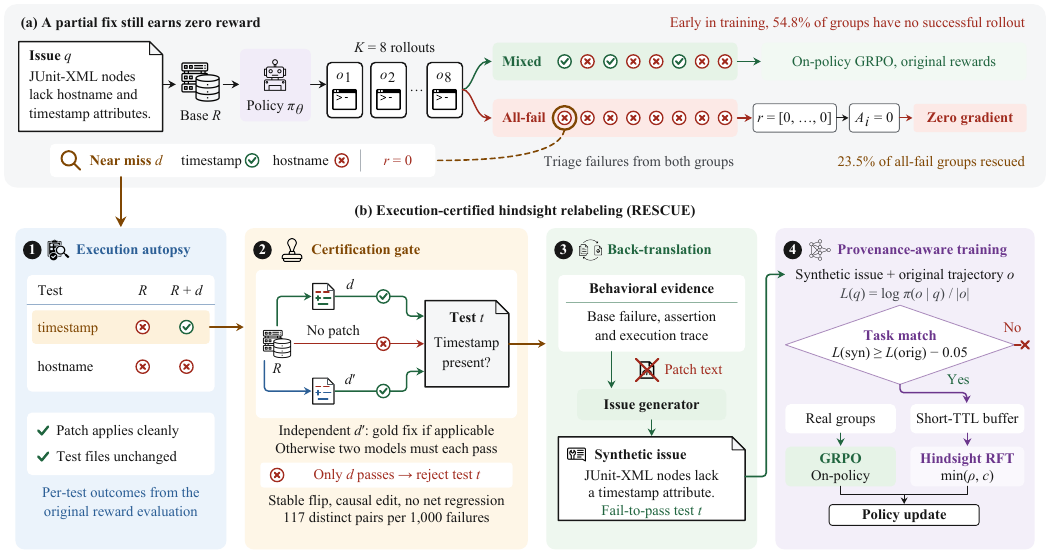}

\caption{\method{} overview. Failed rollouts undergo an execution autopsy reusing reward-time test results for free triage, surviving candidates pass a certification gate centered on the \emph{independent-solution} criterion, certified behavior is back-translated into a synthetic issue with fail-to-pass tests, and the resulting pair trains the policy through a capped-likelihood hindsight-RFT channel alongside unmodified on-policy GRPO.}
\label{fig:method}
\end{figure*}

\section{Method}
\label{sec:method}

\method{} adds three stages after ordinary reward computation as shown in Fig.~\ref{fig:method}. An integration rule then incorporates the certified data.

\subsection{Stage 1 Execution Autopsy with Free Triage}
Scoring a rollout already executes $T_{\text{f2p}} \cup T_{\text{p2p}}$ on $R_{\text{base}}+d$. \method{} also records the \emph{per-test} outcomes instead of retaining only their conjunction. It compares these outcomes with measured base outcomes from the group's shared no-patch evaluation rather than relying on asserted outcomes, which flagged $2$ of $25$ pilot instances of \S\ref{sec:pilot} as drift-contaminated. Triage retains a failed rollout as a \emph{recycling candidate} when its patch applies cleanly, flips a strict and non-empty subset of $T_{\text{f2p}}$ or produces another reproducible behavioral change, and leaves test files untouched. Because Stage~1 reuses all of these signals and the reward harness runs every test to completion without short-circuiting, it adds no execution cost.

\subsection{Stage 2 Certification Gate}
\label{sec:gate}
The gate addresses the circularity of defining an issue from the diff evaluated against it. Two failure modes make a synthesized task circular. A test can be \emph{implementation-specific}, satisfiable only through the originating diff's internal structure, or \emph{over-general}, satisfiable by almost any edit that removes the base failure. The independent-solution criterion targets the first mode, and the behavioral-only rule and the audit of \S\ref{sec:mechanism} bound the second. A behavioral change witnessed by an existing or synthesized test $t$ is \emph{certified} only when five checks hold. \textbf{Stable fail-to-pass behavior} requires that $t$ fail on $R_{\text{base}}$ and pass on $R_{\text{base}}+d$, with the transition confirmed by dedicated base and patched executions for a synthesized test, while an existing-test flip is screened for flakiness against the group's $K$ per-rollout records. The \textbf{independent-solution criterion} requires an independent solution $d' \neq d$, the gold patch when available, and otherwise patches sampled from $\geq$2 separate models, both of which must produce patches for which $t$ also passes on $R_{\text{base}}+d'$. For adjacent-defect recycles the uninformative gold patch leaves certification entirely to independent samplers. \textbf{No net regression} requires that outcomes on $T_{\text{p2p}}$ not degrade relative to the measured base. \textbf{Causal attribution} requires that reverting the patch hunks whose line ranges intersect the coverage of $t$ restore the failure of $t$, with partial reverts constructed hunk-wise, which attributes the pass to the edit rather than the environment. The revert runs on synthesized-test witnesses, since an existing-test flip is already attributed by the reward-time per-test record against the measured base. \textbf{Behavioral rather than structural validation} requires that $t$ exercise public APIs or user-visible behavior and never read source text, assert on diff contents, or import private implementation details.

Certified candidates are deduplicated against previously recycled tasks by a signature over repository, covered files, and flipped test. Flaky tests, drift, and suite gaming remain risks \citep{wang2026verification}, met by the stability screen, measured-base referencing, and test-file immutability. Reproduction-test synthesis is unreliable \citep{mundler2024swtbench, soni2026swetester}, so the gate prioritizes precision, dropped candidates cost \emph{recall}, and the audited residue of \S\ref{sec:mechanism} bounds what slips through.

\subsection{Stage 3 Back-Translation}
For each certified, deduplicated change, we synthesize a natural-language issue $q_{\text{syn}}$ from the \emph{behavioral evidence}. This evidence includes the failing observation on the base repository, the test's assertion semantics, and the execution trace. The generator does not receive the patch text, so the issue describes a defect rather than a solution. Following SWE-Next's style controls, the generator conditions few-shot on real GitHub issues and stochastically introduces human-report underspecification, reducing drift toward uniform wording \citep{liang2026swenext}. The synthesized task inherits $t$ as its $T_{\text{f2p}}$ and the repository's passing suite as $T_{\text{p2p}}$.

\subsection{Integrating Capped-Likelihood Hindsight RFT with GRPO}
\label{sec:objective}
A recycled pair $(q_{\text{syn}}, o)$ is \emph{doubly off-policy}. The trajectory $o$ was sampled from an earlier policy $\pi_{\theta_{\text{old}}}$ and was conditioned on $q_{\text{orig}}$ rather than $q_{\text{syn}}$. Injecting it into GRPO groups is unsound, since no importance ratio to a real sampling distribution exists for a \emph{curated} trajectory never drawn under $q_{\text{syn}}$, and a singleton group has zero within-group advantage, reproducing the original problem. Fresh on-policy groups for $q_{\text{syn}}$ would be sound but cost extra rollouts, quantified in \S\ref{sec:ablations}.

\method{} therefore uses a separate weighted maximum-likelihood channel for recycled pairs.
\begin{align}
\label{eq:objective}
\mathcal{L}(\theta) ={}& \mathcal{L}_{\text{GRPO}}(\theta,\, \mathcal{D}_{\text{real}}) \nonumber \\
&- \lambda \!\!\sum_{(q_{\text{syn}},\, o) \in \mathcal{B}} \!\! \min\!\big(\rho_\theta(o),\, c\big)\, \log \pi_\theta(o \mid q_{\text{syn}}),
\end{align}
We minimize Eq.~\ref{eq:objective}, whose first term is the negated GRPO surrogate. Here, $\rho_\theta(o) = \big(\pi_\theta(o \mid q_{\text{syn}}) / \pi_{\theta_{\text{ref}}}(o \mid q_{\text{syn}})\big)^{1/|o|}$ with $|o|$ the count of policy-emitted tokens, environment observations being masked from all likelihoods here and in the task-match gate. One forward pass computes it as a stop-gradient constant. The reference policy $\pi_{\theta_{\text{ref}}}$ is the policy snapshot taken when the pair enters the buffer and is fixed for the pair's lifetime. The cap $c$ follows V-trace-style weighting \citep{espeholt2018impala}. The short-TTL buffer $\mathcal{B}$ holds recycled pairs at a mixing ratio $\mu$ of recycled to real examples in the training stream. Reweighting curated samples provides no unbiased off-policy correction, so the ratio is a staleness control rather than a coherence filter, and at the selected TTL the weighting is nearly inert, with mean applied weight 0.95, a staleness safeguard rather than a source of gain. At admission, however, $\rho{=}1$ regardless of the absolute likelihood because the numerator and denominator share the snapshot. An incoherent pair is therefore \emph{not} suppressed automatically. The explicit \emph{task-match gate} enforces coherence. A pair enters $\mathcal{B}$ only if length-normalized $\log\pi_\theta(o \mid q_{\text{syn}}) \geq \log\pi_\theta(o \mid q_{\text{orig}}) - \epsilon$. This check uses two forward passes with $\epsilon{=}$0.05 nats/token, requiring the relabeled issue to explain the trajectory within $\epsilon$ of the original. The gate rejects 9\% of back-translated pairs as detailed in \S\ref{sec:mechanism}. Recycled pairs never enter the original task's group and still score zero under $q_{\text{orig}}$, so deliberate failure earns no reward on the original task \citep{andrychowicz2017hindsight}, though the channel does reward partial-fix trajectories, a drift bounded in \S\ref{sec:ablations}.

\subsection{Cost Accounting}
\label{sec:accounting}
\method{}'s overhead depends on the witness type. Recycles witnessed by an \emph{existing} test flip need no extra execution, since they reuse reward-time results and the gold patch satisfies the independent-solution criterion by construction. Synthesized-test recycles require $2$ executions for the fail-to-pass check, 2 single-shot patch samples plus occasional retries, and $\leq$2 executions for independent-solution certification. Both witness types require one back-translation call using $\sim$3K tokens and one reference forward pass during training. Table~\ref{tab:accounting} reports totals for the training runs in \S\ref{sec:experiments}. Certification adds executions equal to 14.8\% of the policy-rollout count, while end-to-end cost increases by 18.2\%. The end-to-end figure already includes the 1.20$\times$ gradient tokens, so the equal-cost block of Table~\ref{tab:main} equalizes the cost-weighted total over rollouts, executions, and training tokens. Headlines fix the dominant \emph{policy-rollout} budget.

\begin{table}[t]
\centering
\footnotesize
\begin{tabular}{@{}lrrr@{}}
\toprule
Axis, per run & Discard & \method{} & $\Delta$ \\
\midrule
Policy rollouts, multi-turn & 24.0k & 24.0k & n/a \\
Scoring + group-base execs & 27.0k & 27.0k & n/a \\
Certification executions & 0 & 3.55k & +14.8\% \\
Cert.\ samples / BT calls & 0 & 2.1k / 2.0k & n/a \\
Gradient tokens & 1.00$\times$ & 1.20$\times$ & +20\% \\
End-to-end GPU/API cost & 1.00$\times$ & 1.182$\times$ & +18.2\% \\
\bottomrule
\end{tabular}
\caption{Four-axis cost accounting. The certification-execution $\Delta$ is a fraction of the policy-rollout count, gradient-token and end-to-end entries are ratios to discard's own totals, and the equal-cost block of Table~\ref{tab:main} grants discard this overhead as extra rollouts.}
\label{tab:accounting}
\end{table}

\section{Experimental Setup}
\label{sec:experiments}

\paragraph{Training.} We use Qwen2.5-Coder-7B/14B-Instruct policies with a minimal bash-centric agent scaffold. The training pool holds 500 SWE-Gym and 500 R2E-Gym instances after the base-referenced drift screening of \S\ref{sec:method}. We train with GRPO at group size $K{=}8$ and 24{,}000 rollouts per run, with AdamW and cosine decay, truncating rollouts at 32 turns or 16k tokens. We select $\mu{=}$0.2, $c{=}$2, and $\lambda{=}$0.5 on a 150-task development split disjoint from the training pool and evaluation set, and use 5 seeds throughout. Back-translation uses a frozen DeepSeek-V3.2 generator. When gold patches are unavailable, certification uses Llama-3.3-70B and GLM-4.5-Air as samplers, both \emph{cross-family} relative to the Qwen policy since a same-family sampler could share implementation fingerprints, with both required to agree. Runs use 8$\times$A100-80GB with verl \citep{sheng2025hybridflow} and containerized sandboxes.

\paragraph{Evaluation.} We measure held-out resolution on 200 repository-disjoint SWE-bench Verified instances \citep{chowdhury2024swebenchverified} with official images and \emph{never} evaluate on synthetic tasks. The subset runs about 1.06 times the full-500 rate for the same systems. Instances follow a deterministic capped-uniform rule. Guardrails are mean patch size, $T_{\text{p2p}}$ regression rate, and edit-location precision against gold files.

\paragraph{Baselines.} \textbf{Discard} is standard GRPO. \textbf{Dynamic sampling} filters zero-reward-variance groups and resamples tasks until each batch holds 30 gradient-bearing groups within the fixed rollout budget, isolating that component of \citet{yu2025dapo}. \textbf{Partial credit} rescores failures on the original task with fractional test passes \citep{wang2026beyond}. \textbf{Replay} reuses past high-advantage rollouts \citep{yoo2026rollout}. \textbf{AgentHER-style} uses LLM-judge consensus and matched-token SFT \citep{ding2026agenther}. \textbf{Subtask-SFT} applies plain SFT to the \emph{passed existing-test subset}. \textbf{SSR-lite} recycles failure states into future tasks per \citet{wei2025selfplay}, with \textbf{\method{}+SSR-lite} testing orthogonality.

\paragraph{Measured pipeline validation.}
\label{sec:pilot}
We validated the pipeline end-to-end on $25$ SWE-bench Lite instances at $135$ container executions, using \emph{gold-degradation surrogates}, hunk-deleted gold patches with known ground truth. Base-referenced screening flagged $2$ of $25$ instances, or $8\%$, as drift-contaminated and removed them. The full gate certified $5$ of the $23$ retained, causal attribution confirmed all $5$ at $3.2\%$ of container time, and back-translation produced leak-free issues in all $5$. A second surrogate study exercised the synthetic-test channel on $38$ candidates whose patches flip \emph{no} existing test, some yielding two tests. The gate rejected $31$ of $45$ generated tests, with the independent-solution criterion alone intercepting $16$ that had passed fail-to-pass screening. In candidate terms the full gate certifies $7$, and dropping that criterion would have admitted $7$ false-positive candidates, equaling the true positives. Screening the training gyms found drift in $0$ of $73$ instances. Surrogate failures are cleaner than real policy failures, so these results validate the machinery, not the training-time rates of \S\ref{sec:mechanism}.

\begin{table}[t]
\centering
\footnotesize
\setlength{\tabcolsep}{2.5pt}
\begin{tabular}{@{}lcccc@{}}
\toprule
Method & 7B & $\Delta$ & 14B & $\Delta$ \\
\midrule
\multicolumn{5}{@{}l}{\emph{Matched 24.0k-policy-rollout budget}} \\
GRPO-discard & 14.1 $\pm$ 0.6 & 0.0 & 21.4 $\pm$ 0.7 & 0.0 \\
\;+ partial credit & 15.3 $\pm$ 0.7 & +1.2 & 22.3 $\pm$ 0.6 & +0.9 \\
\;+ replay & 15.0 $\pm$ 0.5 & +0.9 & 22.1 $\pm$ 0.8 & +0.7 \\
\;+ dynamic sampling & 16.0 $\pm$ 0.7 & +1.9 & 22.8 $\pm$ 0.7 & +1.4 \\
AgentHER-style & 15.7 $\pm$ 0.7 & +1.6 & 22.4 $\pm$ 0.8 & +1.0 \\
Subtask-SFT & 16.9 $\pm$ 0.7 & +2.8 & 23.6 $\pm$ 0.7 & +2.2 \\
SSR-lite & 16.4 $\pm$ 0.8 & +2.3 & 23.0 $\pm$ 0.7 & +1.6 \\
\method{} (ours) & \textbf{18.2 $\pm$ 0.6} & \textbf{+4.1} & \textbf{24.8 $\pm$ 0.6} & \textbf{+3.4} \\
\method{} + SSR-lite & 19.6 $\pm$ 0.7 & +5.5 & 26.1 $\pm$ 0.8 & +4.7 \\
Subtask-SFT $+$ \method{} & 18.7 $\pm$ 0.7 & +4.6 & 25.2 $\pm$ 0.8 & +3.8 \\
\midrule
\multicolumn{5}{@{}l}{\emph{Equal end-to-end cost}} \\
GRPO-discard, 28.4k & 14.9 $\pm$ 0.6 & 0.0 & 22.0 $\pm$ 0.7 & 0.0 \\
\;+ dyn.\ sampling, 28.4k & 16.6 $\pm$ 0.7 & +1.7 & 23.3 $\pm$ 0.7 & +1.3 \\
Subtask-SFT, 26.8k & 17.3 $\pm$ 0.7 & +2.4 & 23.9 $\pm$ 0.7 & +1.9 \\
\method{}, 24.0k & 18.2 $\pm$ 0.6 & +3.3 & 24.8 $\pm$ 0.6 & +2.8 \\
\bottomrule
\end{tabular}
\caption{Resolution rate (\%) on repository-disjoint SWE-bench Verified-200, mean $\pm$ SE over 5 seeds. The upper block fixes policy rollouts; the lower block equalizes end-to-end cost using fresh-schedule extensions. $\Delta$ is percentage points over GRPO-discard within each block. Seed SE excludes instance-sampling uncertainty.}
\label{tab:main}
\end{table}

\section{Results}
\label{sec:results}

\subsection{Main Comparison}
Table~\ref{tab:main} reports held-out resolution. \method{} improves over GRPO-discard by +4.1 points for 7B and +3.4 for 14B at paired bootstrap $p<$0.01; equal-cost margins remain +3.3 and +2.8. Partial credit cannot help when its scores do not separate rollouts: in 61\% of all-fail groups all rollouts tie, 89\% at zero, so $\sigma_r{=}0$. Restricting recycling to tied groups and their complement yields +3.4 and +1.1, a direct contrast of +2.3 with interval [+0.8, +3.8].

A post-hoc audit finds 18\% of AgentHER-style judge-approved relabels fail the fail-to-pass check, making its +2.5 gap to \method{} a compound oracle-and-pipeline contrast. Subtask-SFT trails by 1.3 points at matched budget ($p=$0.04) and by 0.9 at equal cost (interval [$-$0.3, +2.1], $p=$0.15), unresolved at our power. Combining it with \method{} reaches 18.7\% and 25.2\%, consistent with overlap through the existing-test channel.

\method{} exceeds SSR-lite at paired $p=$0.03; their mildly sub-additive combination reaches 19.6\% and 26.1\%. Dynamic sampling \citep{yu2025dapo} gains +1.9 by packing gradient-bearing groups into full batches but adds no information. \method{} instead converts 23.5\% of discarded groups, raising gradient-bearing yield from 0.446 to 0.554 at 1.182$\times$ cost, versus 1.242$\times$ for equivalent resampling; this comparison still favors \method{} because a rescued group supplies 1.7 relabeled pairs rather than $K$ scored rollouts.

The two responses are complementary, resampling removes exactly the population \method{} recycles, and their stack reaches 19.1\% and 25.6\%. The rerun R2E-Gym distillation checkpoint stays ahead at 14B, 29.0 against 24.8, under its own four-tool scaffold and teacher supervision, while at 7B \method{} closes most of that gap, 18.2 against 19.5, without teacher trajectories.

\begin{figure*}[t]
\centering
\includegraphics[width=\textwidth]{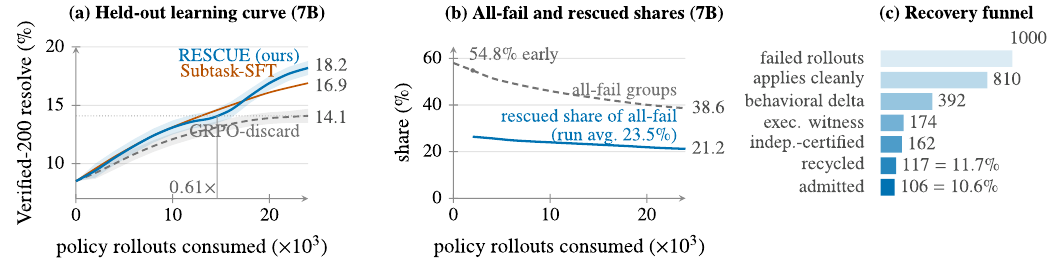}
\caption{Training dynamics and recovery mechanism for 7B over 5 seeds. (a) Held-out resolution against policy rollouts with $\pm$1 SE bands. (b) The all-fail share of groups and the rescued share of all-fail groups, averaging 23.5\%. (c) The recovery funnel per 1{,}000 failed rollouts, to 11.7\% recycled and 10.6\% admitted.}
\label{fig:curves}
\end{figure*}

\subsection{Mechanism Analysis}
\label{sec:mechanism}
\paragraph{Which failures become certifiable?} Figure~\ref{fig:curves}c traces the funnel per 1{,}000 failed rollouts: 810 apply, 392 change behavior, and 174 carry an executable witness. Independent-solution certification retains 162; regression, attribution, and deduplication retain 117 (11.7\%), within the prespecified 5--18\% band; and task matching admits 106 (10.6\%). The synthesized channel retains 33 of 45 witnesses after certification. Recycling is 24.5\% in mixed groups but 5.0\% in all-fail groups. Certified recycles are 74\% partial fixes, 7\% adjacent-defect repairs, and 19\% robustness hardening.

\begin{table}[t]
\centering
\footnotesize
\setlength{\tabcolsep}{4pt}
\begin{tabular}{@{}lcccc@{}}
\toprule
Certificate source & Recycles & Resolve & P2P reg. & Residue \\
\midrule
Existing-test only & 86 & 17.3 $\pm$ 0.6 & 2.8\% & 2\% \\
Synthesized only & 31 & 15.9 $\pm$ 0.7 & 3.2\% & 9\% \\
Both, full \method{} & 117 & 18.2 $\pm$ 0.6 & 2.9\% & 4\% \\
\bottomrule
\end{tabular}
\caption{Certificate-source ablation for 7B at matched budget. Recycles are certified tasks per 1{,}000 failures before task matching; residue is the near-tautological share.}
\label{tab:sources}
\end{table}

\paragraph{Do both witness channels matter?} Table~\ref{tab:sources} trains on each certificate source alone at the same budget. The existing-test channel alone recovers 17.3\% and the synthesized-test channel alone 15.9\%, against 18.2\% jointly, so the two channels are mildly sub-additive, and the synthesized channel carries most of the audit residue, consistent with the certificate doing its discriminative work there. Per certified task the synthesized channel is about half again as valuable, 1.8 points from 31 recycles against 3.2 from 86, supporting its execution overhead. The existing-flip channel consumes exactly the per-test record that fractional scoring consumes, so its +3.2-point gain against partial credit's +1.2 tracks the changed conditioning rather than extra information, though the objectives also differ.

\paragraph{Do certified recycles rescue all-fail groups?} Early in training 54.8\% of groups are all-fail, and \method{} recovers a certified positive from 23.5\% of them, the \emph{rescue rate}. Independence would predict 63\% from the 11.7\% per-failure rate, or 34\% from the all-fail conditional 5.0\%, so \emph{mixed}-group concentration of near misses and within-group clustering both depress the observed value. All-fail groups average only 0.4 recycles, clustered into rescued groups that average 1.7, so rescue restores a gradient without recovering the full group budget. In Figure~\ref{fig:curves} the SE bands separate after roughly 18{,}000 rollouts, and \method{} reaches discard's final resolution with 0.61$\times$ the rollouts, or 0.70$\times$ with certification-execution overhead pro rata. The curve's mid-run inflection tracks the channel's own throughput, which rises from 90 to 124 admitted pairs per 1{,}000 failures between the halves of the run.

\paragraph{Does the gain track the all-fail rate?} If \method{} works through rescued groups, its advantage should track all-fail prevalence, which group size controls at fixed budget. In Table~\ref{tab:ksweep} the early-training all-fail fraction falls from 63.1\% at $K{=}4$ to 51.5\% at $K{=}16$ and the gain falls faster still. All-fail fraction and gain fall together, correlating at 0.81 across the 15 seed-level paired contrasts; within-setting correlations run 0.78 to 0.93 and a within-setting permutation test gives $p=$0.001. Group size manipulates the all-fail rate by design yet also changes the group count, so the sweep supports the rescue mechanism without isolating it.

\begin{table}[t]
\centering
\footnotesize
\begin{tabular}{@{}lcccc@{}}
\toprule
Setting & All-fail & Discard & \method{} & $\Delta$ \\
\midrule
$K{=}4$ & 63.1\% & 13.5 $\pm$ 0.7 & 18.0 $\pm$ 0.7 & +4.5 \\
$K{=}8$ (default) & 54.8\% & 14.1 $\pm$ 0.6 & 18.2 $\pm$ 0.6 & +4.1 \\
$K{=}16$ & 51.5\% & 14.4 $\pm$ 0.7 & 17.5 $\pm$ 0.7 & +3.1 \\
\midrule
Lite-150, 7B ckpts. & n/a & 10.8 $\pm$ 0.6 & 13.6 $\pm$ 0.6 & +2.8 \\
Llama-3.1-8B & n/a & 9.3 $\pm$ 0.6 & 11.9 $\pm$ 0.7 & +2.6 \\
\bottomrule
\end{tabular}
\caption{The top block sweeps group size at a fixed 24{,}000-rollout budget, and the bottom block reports benchmark and model-family transfer, 5 seeds throughout.}
\label{tab:ksweep}
\end{table}

\paragraph{Are recycled tasks real tasks?} Two annotators and an LLM judge blindly reviewed 100 recycled tasks under a four-level rubric, Cohen's $\kappa=$0.71. They rated 78\% semantically non-trivial with 4\% post-gate tautology residue. A human rewrite of 30 recycled issues stripping test-derived wording found none load-bearing, a qualitative check complementing the leak audit. The concurrent policy re-solves 52\% of recycled tasks versus 28\% of real tasks, so recycled tasks are easier and may form an implicit curriculum \citep{andrychowicz2017hindsight}. A difficulty-matched stream recovers +2.1 of the +4.1-point gain; the remainder tracks the policy's own certified failures.

\begin{table}[t]
\centering
\footnotesize
\begin{tabular}{@{}lccc@{}}
\toprule
Variant & Resolve & Patch len & P2P reg. \\
\midrule
\method{} (full) & \textbf{18.2} & 44 & 2.9\% \\
\;w/o certification gate & 15.8 & 58 & 6.7\% \\
\;w/o independent-solution & 16.7 & 47 & 3.8\% \\
\;gold-free certification & 17.5 & 44 & 3.0\% \\
\;fresh-group RL variant & 18.5$^{\dagger}$ & 45 & 3.0\% \\
\;difficulty-matched control & 16.2 & 44 & 3.1\% \\
\;w/o task-match gate & 17.6 & 46 & 3.3\% \\
\midrule
\;final patch only & 17.4 & 43 & 3.1\% \\
\;certified-behavior segment & 18.4 & 45 & 2.8\% \\
\;teacher-regenerated traj. & 18.3 & 44 & 3.0\% \\
\;w/o back-translation & 16.8 & 45 & 3.1\% \\
\bottomrule
\end{tabular}
\caption{7B ablations; per-row SE is $\pm$0.5--0.9 and $^{\dagger}$ marks 30\% extra rollout cost. Removing independent-solution certification raises tautology residue from 4\% to 22\%. The lower block varies hindsight-channel content.}
\label{tab:ablations}
\end{table}

\subsection{Ablations and Guardrails}
\label{sec:ablations}
In Table~\ref{tab:ablations}, uncertified relabels cut resolution from 18.2\% to 15.8\%, double regressions, and inflate patches from 44 to 58 lines. Dropping only the independent-solution criterion recovers part of the loss but multiplies tautology residue. A \emph{gold-free} variant instead disables the gold patch and certifies both witness channels against the two cross-family samplers alone. It keeps 93 of 117 recycles per 1{,}000 failures and reaches 17.5\% at 7B and 24.2\% at 14B, 83\% of the matched-budget gain, while audited residue falls to 3\%, at 1.24$\times$ end-to-end cost, so the curated-benchmark privilege prices the certificate rather than validating it. The statistically pure fresh-group variant, one $K{=}4$ group per admitted task, reaches 18.5\% within 1 SE at paired $p=$0.62 but needs 30\% more rollouts, so the integration rule saves cost, and the uncapped variant diverged. The trajectory-scope block supports the full trajectory, whose exploration prefix adds 0.8 points over the final patch alone, and the certified-behavior segment edges it by 0.2 at paired $p=$0.55 but needs hunk-to-turn span attribution, so we keep the simpler default. Conditioning on the certified test instead of a back-translated issue loses 1.4 points. Removing the \emph{task-match gate} leaves resolution within one SE at 17.6\% yet doubles audit-detected incoherent pairs, 4 to 8\%. Unrelated difficulty-matched tasks at the same 52\% re-solve rate and budget reach only 16.2\%, a $+$2.0 gap at paired $p=$0.02 consistent with own-failure content mattering. Guardrails stay healthy from discard to \method{}, patch length 41 to 44 lines, regressions 3.1\% to 2.9\%, edit precision 61\% to 66\%.

The difficulty stratification shows the mean gain largest in the easier half, as expected for a mechanism recycling near misses, from +7.6 in the easiest quartile to +2.8 in the hardest, whose interval [$-$1.8, +7.4] remains compatible with a small benefit or none. A subtler risk is \emph{satisficing drift} toward easily certified incomplete edits, yet hardest-quartile resolution rises from 7.2 to 9.2\% between mid-training and the end.

Table~\ref{tab:ksweep}'s bottom block shows the contrast preserved on repository-disjoint Lite-150 and under Llama-3.1-8B retraining with swapped cross-family samplers at 9.4\% certification.

\section{Limitations}
The 11.7\% recycling and 23.5\% rescue rates should fall as policies improve, the certificate leaves the over-general mode to audits, rescued-group attribution is supported rather than isolated, and we ran no SFT warm start. Gold patches, a curated-benchmark privilege, discharge 165 of the 174 executable witnesses, and the gold-free variant of \S\ref{sec:ablations} keeps 83\% of the gain at 1.24$\times$ cost while resting on frontier-model agreement, so the pipeline is not teacher-free. About half the gain tracks easier tasks, absolute rates trail the released R2E-Gym checkpoint, results are Python-only, and fixed-subset sampling uncertainty exceeds seed variance.

\section{Conclusion}
\method{} turns certified failures into supervision: execution supplies the oracle, independent solutions certify transfer, and task matching preserves coherence. Recovering zero-gradient groups improves rollout efficiency without weakening on-policy GRPO or executable reward semantics. More broadly, binary-reward failures need not be discarded when their behavioral outcomes can be independently certified and expressed as coherent tasks.

\bibliography{ehr_refs}

\clearpage
\setcounter{table}{0}
\setcounter{figure}{0}
\setcounter{equation}{0}
\renewcommand{\thetable}{S\arabic{table}}
\renewcommand{\thefigure}{S\arabic{figure}}
\renewcommand{\theequation}{S\arabic{equation}}
\appendix

\section{Full Hyperparameters and Training Loop}
\label{app:hparams}
Table~\ref{tab:hparams} lists the complete training configuration. Grids were searched on the 150-task development split with the selection criterion of main paper \S5, and all other values follow the cited baselines' recommended settings. Algorithm~\ref{alg:ehr} reproduces the full training loop that main paper \S4 describes stage by stage.

\begin{algorithm}[t]
\caption{One \method{} training iteration}
\label{alg:ehr}
\begin{algorithmic}[1]
\REQUIRE policy $\pi_\theta$, tasks $\mathcal{T}$, group size $K$, recycle buffer $\mathcal{B}$, mixing ratio $\mu$, weight cap $c$
\STATE sample tasks from $\mathcal{T}$, roll out $K$ trajectories each, score with per-test base-referenced execution
\STATE $\theta \leftarrow$ GRPO step on real groups \hfill $\triangleright$ unchanged
\FOR{each \emph{failed} rollout $o$ with patch $d$}
  \STATE \textbf{triage} using reused results at no cost, requiring clean apply, a strict $T_{\text{f2p}}$-subset flip or behavioral delta, and untouched tests
  \STATE \textbf{certify} per main paper \S4.2 with stable F2P, \emph{independent-solution}, no net regression, causal attribution, and behavioral-only checks
  \STATE \textbf{dedup} by repository, files, and test signature, then \textbf{back-translate} $q_{\text{syn}} \leftarrow$ issue from behavioral evidence without patch text, and attach $t$ as $T_{\text{f2p}}$
  \STATE push $(q_{\text{syn}}, o)$ into $\mathcal{B}$ with short TTL if the task-match gate passes
\ENDFOR
\STATE $\theta \leftarrow$ hindsight-RFT step on $\mathcal{B}$ at ratio $\mu$, weights $\min(\rho_\theta, c)$ \hfill $\triangleright$ main paper Eq.~1
\end{algorithmic}
\end{algorithm}

\begin{table}[t]
\centering
\small
\setlength{\tabcolsep}{4pt}
\begin{tabular}{@{}ll@{}}
\toprule
GRPO group size $K$ & 8 \\
Rollout budget per run & 24{,}000 \\
Max turns / tokens per rollout & 32 / 16{,}384 \\
Optimizer, LR, schedule & AdamW, $1{\times}10^{-6}$, cosine \\
Global batch, tasks $\times K$ & $30 \times 8$ \\
GRPO KL coefficient & $10^{-3}$ \\
Rollout sampling temperature & 0.8 \\
Evaluation decoding & greedy, 32 turns \\
Hindsight weight $\lambda$ & 0.5, grid $\{0.1, 0.25, 0.5, 1.0\}$ \\
Mixing ratio $\mu$ & 0.2, grid $\{0.1, 0.2, 0.3\}$ \\
Weight cap $c$ & 2, grid $\{1, 2, 4, \infty\}$ \\
Buffer TTL & 2 iterations, grid $\{1, 2, 4\}$ \\
Task-match gate $\epsilon$ & 0.05 nats/tok, grid $\{$off$, 0.05, 0.1\}$ \\
Certification samplers & 2, single-shot, $T{=}$0.6 \\
Sandbox container & 4 vCPU, 8\,GB RAM, x86\_64 \\
\bottomrule
\end{tabular}
\caption{Complete hyperparameters.}
\label{tab:hparams}
\end{table}

\section{Prompts}
\label{app:prompt}

\paragraph{Back-translation prompt, abridged.}
{\footnotesize\ttfamily You are writing a GitHub issue for repository \{repo\}. You are given the observed failing behavior \{base\_observation\}, the assertion semantics of a test capturing expected behavior \{test\_spec\}, and an execution-trace excerpt \{trace\}. Write the issue a real user could have filed before any fix existed, describing symptoms and expected behavior only, and never mention tests, patches, or fix paths. Match the exemplars' tone and vagueness, and with probability 0.3 omit reproduction steps. \{exemplars\}}\par
The generator never sees the patch diff. Deduplication uses the repository, covered-files, and flipped-test signature of main paper \S4.2.

\paragraph{Certification-sampler prompt, abridged.}
{\footnotesize\ttfamily You are fixing a bug in repository \{repo\}. A test that captures the expected behavior is provided as \{test\_source\}. On the current checkout the test fails with \{base\_failure\}. Produce a single unified diff against the checkout that makes this test pass without modifying any test files. Output only the diff.}\par
Samplers receive the repository, the candidate test $t$, and the base failing observation, but never the originating diff $d$ or the synthesized issue.
Test-conditioned repair is intentional: the certificate tests $t$'s cross-implementation transfer, not its secrecy (main paper \S4.2).

\noindent\begin{minipage}{\columnwidth}
\section{Audit Rubric}
\label{app:rubric}
Each sampled recycled task is rated on four dimensions. \emph{Specificity} asks whether a concrete misbehavior is identified, \emph{plausibility} whether a human user could have filed it, \emph{behavioral substance} whether the test asserts observable behavior rather than implementation, and \emph{non-triviality} whether it is more than a formatting or constant change.
\end{minipage}
Each dimension uses a four-level scale from 0 for absent to 3 for strong, and an item counts as ``semantically non-trivial'' when it scores $\geq 2$ on all four dimensions and $\geq 3$ on at least two. Two human annotators and an LLM judge rate independently, and majority vote decides. Disagreements on 11\% of items are resolved by adjudication, and Cohen's $\kappa$ is reported on the pre-adjudication human labels. The two human annotators alone reproduce every reported category within 2 points of the three-way vote, and audited tasks are drawn uniformly from the default run's admitted set. Table~\ref{tab:auditcmp} gives the post-gate label distribution beside two comparison conditions audited under the same rubric, and both ablated conditions multiply the near-tautological or incoherent shares.

\paragraph{Task-match gate.}
Both scores are length-normalized token log-likelihoods under the current policy, computed in two forward passes on the same trajectory tokens with only the task prompt swapped between $q_{\text{syn}}$ and $q_{\text{orig}}$, and no generation is involved.

\begin{table*}[t]
\centering
\small
\begin{tabular}{@{}lcccc@{}}
\toprule
Share of 100 tasks, \% & \method{} & w/o t.-match & w/o indep.\ sol. & Judge \\
\midrule
Semantically non-trivial & 78 & 74 & 56 & 49 \\
Minor but valid & 14 & 14 & 16 & 19 \\
Near-tautological & 4 & 4 & 22 & 17 \\
Incoherent & 4 & 8 & 6 & 15 \\
\bottomrule
\end{tabular}
\caption{Audit label distributions for full \method{}, for the ablation without the task-match gate, for certification without the independent-solution criterion, and for the AgentHER-style judge-consensus relabels of main paper \S5, each on 100 sampled tasks.}
\label{tab:auditcmp}
\end{table*}

\section{Funnel-Staged Cost Ledger}
\label{app:ledger}
Table~\ref{tab:ledger} charges every execution \method{} adds, staged along the recovery funnel of main paper \S6.2. Triage and existing-test-flip certification reuse reward-time results and are execution-free, and the synthesized-test channel carries almost the entire overhead. At the run-average 70\% failure rate, 211 executions per 1{,}000 failures equal +14.8\% of the policy-rollout count, and the overhead scales with the failure rate, spanning 13\% to 17\% across the 60\% to 80\% range. Certification uses 125 single-shot generations per 1{,}000 failures, from 60 synthesized-test candidates times 2 samplers plus retries, and patches are generated for every candidate to support the protocol study of App.~H, while training-run certification consumes them only where the gold patch is uninformative. Back-translation uses 119 calls, the 117 recycled tasks plus retries, at $\sim$3K tokens each. Test synthesis is attempted only on candidates whose behavioral delta reproduces across both triage runs and localizes to a single module, which selects 60 of the 263 non-flip behavioral deltas per 1{,}000 failures. End-to-end cost aggregates GPU, CPU-container, and API spend at measured cost shares of 83\%, 9\%, and 8\%, so the 1.182$\times$ multiplier is cost weighted. Failed certifications are charged to \method{} in all matched-budget comparisons.

\begin{table}[t]
\centering
\small
\setlength{\tabcolsep}{3pt}
\begin{tabular}{@{}p{0.36\columnwidth}r p{0.40\columnwidth}@{}}
\toprule
Stage per 1{,}000 failures & Execs & Note \\
\midrule
Triage / autopsy & 0 & reuses reward-time results \\
Existing-flip certification & 0 & evidence reused, gold patch \\
Synth.\ F2P confirmation & 120 & 60 cand.\ $\times$ base$+$patched \\
Independent-solution runs & 54 & gold $\times$36, samplers $\times$9 adjacent \\
Flakiness + causal re-runs & 37 & 33 hunk-revert $+$ 4 re-runs \\
\midrule
Total & 211 & $=$ +14.8\% of rollouts \\
\bottomrule
\end{tabular}
\caption{Execution ledger by funnel stage. Hunk-revert causal checks measure 3.2\% of container time in the validation pilot (main paper \S5).}
\label{tab:ledger}
\end{table}

\section{Baseline Implementation Parity}
\label{app:baselines}
Each baseline received the same dev-split tuning budget as \method{}, a sweep over its two most sensitive hyperparameters under identical execution accounting. \textbf{Partial credit} sets reward to the fraction of $T_{\text{f2p}}$ passed, regression-gated as in \citet{wang2026beyond}, and we swept the reward floor and normalization. \textbf{Replay} uses a rollout-level buffer of size 2{,}048 with advantage-prioritized sampling at priority exponent $\alpha{=}0.6$ and freshness anchoring per \citet{yoo2026rollout}, and we swept $\alpha$ and the replay ratio. \textbf{AgentHER-style} relabels by two-judge consensus from DeepSeek-V3.2 and GLM-4.5-Air at confidence gate 0.8 on the same failed rollouts \method{} autopsies, consumes the relabeled pairs as SFT at exactly \method{}'s token budget with $\lambda$ and $\mu$ shared, and we swept the confidence gate and mixing ratio. \textbf{Subtask-SFT} forms a narrower task directly from the passed existing-test subset with plain SFT on the trajectory, and we swept the mixing ratio and subset-size floor. \textbf{SSR-lite} recycles failed-fix repository states as new tasks with an executable-solvability filter, capped at the same synthetic-task token budget, and we swept the injection rate and difficulty filter. \textbf{Dynamic sampling} filters zero-variance groups and draws replacement tasks until each batch holds 30 gradient-bearing groups, capped at 4 oversampling rounds within the fixed rollout budget, and we swept the round cap and whether all-pass groups are also filtered. The method combinations run both components at their separately selected settings with the shared token budget rebalanced. Every baseline searched 9 configurations at 2 seeds on the development split, selected by mean resolution with ties broken toward the cheaper setting, and \method{}'s own one-factor-at-a-time grids of App.~A span 13 configurations at the same 2 seeds, with the full held-out sweep in H.2. In the equal-cost block of the main table, Subtask-SFT extends to 26.8k rollouts, matching \method{}'s end-to-end cost given its token-only overhead of 1.06$\times$. Post-hoc execution audits, the 18\% judge-approval failure rate of main paper \S6.1, run identically for all relabeling baselines.

\section{Statistical Protocol}
\label{app:stats}
Headline tables report mean $\pm$ SE over 5 seeds. Per-seed SD ranges 1.0 to 2.0 points at 7B depending on method, and each trained row's SE reflects that method's own seed variance. Method contrasts use a paired cluster bootstrap that resamples evaluation repositories with replacement, averaging each method's per-instance outcome over the 5 seeds before resampling, with 10{,}000 replicates. Seeds are repeated measures on a fixed instance set rather than independent studies, the same resampling unit produces every interval and $p$-value in the paper including the difficulty-stratified intervals of App.~H, and the ablation grid applies Holm correction. Reported $\pm$ are seed SE on the fixed instance set and exclude instance-sampling uncertainty of roughly $\pm$5 points on absolute rates, while paired contrasts on the same instances are far tighter. We pre-specify the minimal claimed effects for the headline matched-budget contrasts as $+3$ points over discard at both sizes and a $1.3\times$ speedup to discard-final performance at 7B, the size for which we report learning curves. Secondary contrasts, namely the equal-cost block, the transfer rows, and the ablations, are reported with their standard errors rather than against this threshold, with $p$-values given in main paper \S6 for the secondary contrasts we discuss, and contrasts within one SE, such as \method{} against the fresh-group variant, are reported as indistinguishable rather than as wins. We also pre-registered a 5\% to 18\% prior range for the strict recycling rate before training.

\section{Worked Examples}
\label{app:examples}

\paragraph{G.1. Existing-test flip, the modal recycle.}
A \texttt{pytest} training task asks for \texttt{hostname} and \texttt{timestamp} attributes on JUnit-XML \texttt{testsuite} nodes, with two fail-to-pass tests covering the two attributes. A failed rollout threads \texttt{timestamp} through report generation but never touches \texttt{hostname}, earning reward $0$. In the free \emph{autopsy} the per-test record shows a strict subset flip, where the \texttt{timestamp} test now passes, the \texttt{hostname} test still fails, and $T_{\text{p2p}}$ is unchanged. For \emph{certification}, the flip is stable across the group's per-rollout records, where the test fails on base and under the sibling rollouts' patches, the gold patch that implements both attributes also passes the flipped test and satisfies the independent-solution criterion by construction, and the per-test record against the measured base attributes the flip to the patch. \emph{Back-translation} emits \emph{``JUnit-XML \texttt{testsuite} nodes omit the record's timestamp. Expected a \texttt{timestamp} attribute on each generated \texttt{testsuite} element, absent when reports are generated.''} The trajectory fully solves this narrower task, and the pair passes the task-match gate with margin $+0.24$ nats/token.

\paragraph{G.2. Synthesized-test recycle, an adjacent defect.}
While localizing a reported serialization bug in a data-validation library, a rollout's patch incidentally fixed an unrelated off-by-one in nested-field error paths. No existing test covers it, and the reported bug remains unfixed, so reward is $0$. The \emph{autopsy} detects a behavioral delta on the library's error-reporting output. \emph{Test synthesis} produces a test asserting the corrected error path, and it fails on base and passes on the patch across both stability runs. The task's gold patch targets the originally-reported bug and does \emph{not} pass the synthesized test, so certification rests entirely on the independent samplers, and both cross-family samplers, given only the repository, the test, and the base failure, produce patches that pass it. The candidate is certified, and back-translation describes the wrong error path from the failing observation alone. This is the case class where the certificate does its discriminative work, as in main paper \S6.2.

\paragraph{G.3. Two rejections.}
The first rejected test imported a private helper module and asserted an attribute introduced by the originating patch, so the behavioral-only rule of main paper \S4.2 rejected it outright. The second asserted the exact wording of an error message that only the originating diff produced. It passed fail-to-pass screening, but even with the assertion visible both samplers implemented the natural error path rather than reproducing the quoted string, their patches raised semantically correct errors with different wording, and the test failed the independent-solution criterion. In the surrogate study of main paper \S5, $16$ such tests passed fail-to-pass screening yet failed independence, and without this criterion false-positive certified candidates would have equaled true positives.
\paragraph{G.4. A judge-approved relabel that fails execution.}
This case class produces the 18\% audit failure rate of main paper \S6.1. A rollout asked to fix a crash on missing configuration files ends with a clean log, and both judges approve the relabel ``loads default settings when the configuration file is absent'' because the transcript shows no traceback. The check written from that description fails on the patched repository, since the patch only suppressed the error log while the loader still returns an empty object. Execution-first certification rejects the same candidate at the fail-to-pass stage before any judge call, and the pair never reaches training.

\section{Additional Results and Sensitivity}
\label{app:additional}

\paragraph{H.1. Sampler robustness.}
Table~\ref{tab:samplers} varies the independent-solution protocol on the synthesized-test channel, with 45 stable candidates per 1{,}000 failures. Relaxing the both-must-agree rule certifies more tests but multiplies post-gate tautology residue, and a same-family sampler such as Qwen2.5-72B is most permissive and least safe, consistent with shared implementation fingerprints. These are static re-audits of the default run's candidates, milder than the in-run ablation of main paper \S6.3 where uncertified training degrades subsequent failures. Same-family and cross-family certification agree 0.82 of the time, consistent with the nesting of the certified sets in Table~\ref{tab:samplers}. Adding a third family under 2-of-3 voting buys little over the default. The default row mixes certification routes, gold discharging the 36 candidates whose originating task it covers and samplers the remaining 9, while H.7 reports the all-sampler variant.

\begin{table}[t]
\centering
\small
\begin{tabular}{@{}lcc@{}}
\toprule
Protocol & Certified & Tautology residue \\
\midrule
Both-of-2, cross-family, default & 33/45 & 4\% \\
Any-one-of-2, cross-family & 39/45 & 8\% \\
Single same-family, 72B & 41/45 & 10\% \\
2-of-3, three families & 35/45 & 4\% \\
\bottomrule
\end{tabular}
\caption{Independent-solution protocol variants. Residue comes from the audit rubric of App.~C applied to the full recycled set under each protocol variant.}
\label{tab:samplers}
\end{table}

\paragraph{H.2. Integration-rule sensitivity.}
We report held-out resolution for 7B across the grids of App.~A. Hindsight weight $\lambda$ over $\{0.1, 0.25, 0.5, 1.0\}$ gives 17.4/18.3/18.2/17.6, buffer TTL over $\{1, 2, 4\}$ iterations gives 18.3/18.2/17.8, weight cap $c$ over $\{1, 2, 4, \infty\}$ gives 17.9/18.2/17.8/diverged, mixing ratio $\mu$ over $\{0.1, 0.2, 0.3\}$ gives 17.1/18.2/16.9, and the task-match gate $\epsilon$ over $\{$off$, 0.05, 0.1\}$ gives 17.6/18.2/18.0, where the off value repeats the ablation of the main paper. A fully unweighted channel with $w{\equiv}1$, distinct from the $c{=}1$ cap above, reaches 18.0, within one SE of the default. The held-out peak does not sit at the dev-selected value on every axis, as expected from a 150-task development split. All non-degenerate settings sit within 1.3 points of the selected configuration and stay well above the 14.1 discard baseline, so the channel is stable in a broad basin, and only the uncapped variant fails, matching the divergence reported in main paper \S6.3.

\paragraph{H.3. Gate and witness statistics.}
For the task-match gate, the admitted pairs, 106 of 117 per 1{,}000 failures, clear the threshold by a median of $+0.19$ nats/token, expected since $q_{\text{syn}}$ describes the narrower behavior the trajectory achieved rather than the superset it failed, and the 11 rejected pairs at 9\% sit at a mean of $-0.11$. The 117 recycled tasks per 1{,}000 failures comprise 86 existing-test flips at 73.5\% and 31 synthesized-test recycles at 26.5\%. Of the 45 candidates dropped between independent-solution certification and the task-match gate, deduplication removes 25, all of them duplicate existing-flip signatures from repeated near misses on the same tasks across the pool's 3 epochs, the no-net-regression check removes 18, also in the existing-flip channel since synthesized candidates are pre-selected for single-module behavioral deltas, and causal attribution removes 2 in the synthesized channel.

\paragraph{H.4. Subset-to-full-set calibration.}
Table~\ref{tab:scale} places each system on our repository-disjoint Verified-200 subset and on all 500 SWE-bench Verified instances, with released checkpoints run under their own scaffolds. Across the 12 ratio comparisons the subset runs 1.06 times the full-set rate on average, spanning 1.03 to 1.10, because uniform sampling over repositories downweights the two largest and hardest repositories. All contrasts in the main paper therefore stay within one protocol, and the full-set column places them on the public scale.

\begin{table}[t]
\centering
\small
\begin{tabular}{@{}lcccc@{}}
\toprule
& \multicolumn{2}{c}{7B} & \multicolumn{2}{c}{14B} \\
\cmidrule(lr){2-3}\cmidrule(lr){4-5}
System & V-200 & V-500 & V-200 & V-500 \\
\midrule
SWE-Gym SFT ckpt. & 11.0 & 10.6 & 18.0 & 16.4 \\
R2E-Gym SFT ckpt. & 19.5 & 19.0 & 29.0 & 26.8 \\
Zero-shot & 8.5 & 8.0 & 14.0 & 13.2 \\
GRPO-discard & 14.1 & 13.4 & 21.4 & 20.2 \\
\method{} & 18.2 & 17.2 & 24.8 & 23.4 \\
\method{} + SSR-lite & 19.6 & 18.6 & 26.1 & 24.6 \\
\bottomrule
\end{tabular}
\caption{Each system on the Verified-200 subset and the full 500 instances. Subset values for our methods are the five-seed means of the main paper, full-set values for our methods are single evaluations of the seed-median checkpoint, and full-set values for the released checkpoints are the rates their papers report, so the ratios compare run-level summaries rather than paired reruns.}
\label{tab:scale}
\end{table}

\paragraph{H.5. Buffer and importance-ratio statistics.}
At the run-average 70\% failure rate a 24{,}000-rollout run admits 1{,}781 pairs, the 106 per 1{,}000 failures of H.3. The hindsight channel consumes 4{,}800 pair updates at $\mu{=}$0.2, a mean of 2.7 uses per admitted pair within the TTL of 2 iterations, and 7\% of admitted pairs expire unconsumed. At consumption the length-normalized ratio has median 0.93 with a 5th to 95th percentile range of 0.58 to 1.41, the cap $c{=}2$ binds on 1.8\% of consumptions, and the mean applied weight is 0.95. Recycled trajectories match real trajectory lengths within 6\%, which recovers the 1.20$\times$ gradient-token total of the accounting table in main paper \S4.5. The fresh-group variant of main paper \S6.3 instead samples one $K{=}4$ on-policy group per admitted task, 7{,}124 extra rollouts or +30\%.

\paragraph{H.6. Restricted-recycling runs.}
The two runs of main paper \S6.1 restrict recycling to the exact-tie all-fail groups, the 61\% whose $K$ fractional scores under partial credit are identical so that $\sigma_r{=}0$, with 89\% of the ties at zero and the rest at one shared positive value from an over-general test, and to their complement, where the smallest observed score SD is 0.07 and normalized advantages are order one. Exact-tie and complement groups have rescue rates of 28.0\% and 16.5\%, whose 61/39 weighting recovers the headline 23.5\%. At the default budget over 5 seeds the runs gain +3.4 and +1.1 points over discard, paired intervals [+2.1, +4.7] at $p<$0.01 and [$-$0.2, +2.4] at $p=$0.09, so the complement run alone is not resolved at our power. The resolved statement is their contrast, +2.3 with interval [+0.8, +3.8] at $p=$0.003, and the two gains remain sub-additive against the full method's +4.1, so recycling from the groups where fractional scoring cannot rank rollouts carries most of the gain.

\paragraph{H.7. Gold-free certification.}
Table~\ref{tab:goldfree} re-runs the independent-solution criterion with the gold patch disabled, so both witness channels must be certified by the two cross-family samplers of App.~A under the both-must-agree rule. In the default protocol gold discharges 165 of the 174 executable witnesses per 1{,}000 failures at no extra sampling, the 129 existing-test flips by construction and the 36 synthesized candidates whose originating task it covers, leaving 9 adjacent-defect candidates to samplers. On the existing-flip channel gold-free certification is nested inside the default, since gold passes every flip it defines, so the variant can only lose candidates, and existing tests were written before the originating patch existed and cannot encode its structure, so the 33 flips it loses are dominated by defects the samplers cannot repair rather than by tests exposed as implementation-specific. Deduplication, no-net-regression, and causal attribution then apply at the per-channel rates of H.3, removing 19 and 13 in the existing channel and 2 in the synthesized one, leaving 93 recycles at 9.3\%, inside the pre-registered 5 to 18\% band, and 84 admitted pairs at 8.4\%. Audited tautology residue falls from 4 to 3\%, the weighted $(64{\times}1 + 29{\times}8)/93$, since the existing-flip channel now carries an actual transfer test. Per recycled task the variant is marginally more valuable, 3.4 points from 93 against 4.1 from 117, consistent with a recall loss rather than a quality loss, though sampler failures concentrate on deeper defects, so the surviving set skews shallower than the default one. Costs rise sharply. Certification executions grow from 211 to 505 per 1{,}000 failures, 258 for the existing-flip channel at 129 candidates times 2 samplers and 90 for the synthesized channel once all 45 stable candidates need samplers, which is 35.4\% of the policy-rollout count and 8.48k executions per run against 3.55k, with single-shot generations growing from 125 to 383 per 1{,}000 failures. Under the cost shares of App.~D the end-to-end multiplier becomes 1.24$\times$, so the matching equal-cost comparison grants discard 29.7k rollouts, where it reaches about 15.1\% and the gold-free margin remains +2.4.

\begin{table}[t]
\centering
\small
\begin{tabular}{@{}lccc@{}}
\toprule
Witness class, per 1{,}000 fail. & Cand. & Gold & Sampler only \\
\midrule
Existing-test flip & 129 & 129 & 96 \\
Synth., gold covers task & 36 & 25 & 23 \\
Synth., adjacent defect & 9 & 8 & 8 \\
\midrule
Certified & 174 & 162 & 127 \\
Recycled after later gates & & 117 & 93 \\
Admitted after task match & & 106 & 84 \\
\bottomrule
\end{tabular}
\caption{Static re-certification with the gold patch disabled. The Gold column reproduces the funnel of main paper \S6.2, where existing-test flips pass by construction. Sampler-only figures re-audit the same candidate set, and the retrained gold-free run is a row of main paper Table~5.}
\label{tab:goldfree}
\end{table}

\paragraph{H.8. Resampling versus recovering.}
Let $a$ and $b$ be the all-fail and all-pass shares of sampled groups, so a fraction $1{-}a{-}b$ carries nonzero within-group reward variance and dynamic sampling must draw $1/(1{-}a{-}b)$ groups per gradient-bearing group. Over the default 7B run the rollout-weighted shares are 46\% and 9.4\%, so 0.446 of sampled groups are gradient bearing and the factor is 2.24$\times$; early in training, at 54.8\% and 8.2\%, it is 2.70$\times$, and at $K{=}4$, at 63.1\% and 14.8\%, it is 4.5$\times$. The same shares recover the funnel of main paper \S6.2. Mixed groups succeed on a fraction 0.462 of their rollouts, so an all-fail group contributes 8 failures per group sampled and mixed groups 1.92 against the all-fail channel's 3.68, a total of 5.60 failures per group that reproduces the 70\% run-average failure rate, and the per-failure recycling rates give $(0.245{\times}1.92+0.050{\times}3.68)/5.60=11.7\%$. \method{} adds $0.235{\times}0.460{=}0.108$ recovered groups per sampled group, a yield of 0.554 and a 1.242$\times$ increase that resampling buys only at 1.242$\times$ the rollout cost against \method{}'s 1.182$\times$ end-to-end multiplier. Counting a rescued group as one gradient-bearing unit still overstates \method{}, since rescued groups supply 1.7 relabeled pairs rather than $K$ scored rollouts. Under a fixed rollout budget the filter itself is free, so the matched-budget gain of dynamic sampling in main paper Table~2 reflects batch conditioning rather than added information, discard's effective batch of 30 tasks holding 13.4 gradient-bearing ones on average with a 5th-to-95th range of 9 to 18.

\paragraph{H.9. Seed-level all-fail share and gain.}
Table~\ref{tab:seedscatter} lists the 15 paired contrasts behind the correlation of main paper \S6.2. The all-fail share is each run's average over its first 4{,}000 rollouts, the window that reproduces the early-training rates of main paper Table~4, giving 1{,}000 groups at $K{=}4$, 500 at $K{=}8$, and 250 at $K{=}16$, so the coarser resolution and wider seed spread at $K{=}16$ follow from the group count. Each gain is a difference of two greedy evaluations on the same 200 instances under a shared seed and is therefore a multiple of 0.5 points, which is why gains repeat within a setting. The pooled Pearson correlation is 0.81. Within-setting correlations are 0.78, 0.93, and 0.83 on 5 points each and so carry wide intervals, and demeaning within each setting leaves a pooled association of 0.80, with an exact permutation of the seed pairings within each setting, $(5!)^3$ assignments, giving two-sided $p=$0.001. The correlation therefore does not rest on the three setting means alone, though group size still changes the group count alongside the all-fail rate, the confound main paper \S6.2 acknowledges.

\begin{table}[t]
\centering
\small
\setlength{\tabcolsep}{4pt}
\begin{tabular}{@{}lccccc@{}}
\toprule
Setting & \multicolumn{5}{c}{seeds ordered by all-fail share} \\
\midrule
$K{=}4$ all-fail \% & 62.7 & 63.0 & 63.1 & 63.3 & 63.4 \\
$K{=}4$ gain & +4.0 & +4.5 & +4.5 & +5.0 & +4.5 \\
$K{=}8$ all-fail \% & 54.0 & 54.2 & 54.8 & 55.4 & 55.6 \\
$K{=}8$ gain & +3.5 & +4.0 & +4.0 & +4.5 & +4.5 \\
$K{=}16$ all-fail \% & 50.4 & 50.8 & 51.2 & 52.4 & 52.8 \\
$K{=}16$ gain & +3.0 & +2.5 & +3.0 & +3.5 & +3.5 \\
\bottomrule
\end{tabular}
\caption{Seed-level all-fail share and \method{} gain over discard across the group-size sweep. Row means recover main paper Table~4, all-fail 63.1, 54.8, and 51.5 with gains +4.5, +4.1, and +3.1.}
\label{tab:seedscatter}
\end{table}

\paragraph{H.10. The mid-run inflection.}
\method{}'s held-out curve in main paper Fig.~2a is nearly flat between 12{,}000 and 14{,}000 rollouts and then steepens, and only 1.0 point of the final 4.1-point gap, or 24\%, is present at 12{,}000 rollouts. The channel's own throughput accounts for the shape. The failure rate falls from 74\% in the first half of the run to 66\% in the second, so the halves supply 8{,}880 and 7{,}920 failures, yet admitted pairs rise from 800 to 981, or 90 and 124 per 1{,}000 failures, because near misses concentrate in mixed groups and the mixed-group share grows as the policy improves, and the halves recover the run totals of 16{,}800 failures and 1{,}781 pairs at 10.6\%. Cumulative admitted pairs reach the 1{,}000-task scale of the real training pool at about 14{,}400 rollouts, where the hindsight channel begins to present a task distribution comparable in breadth to the on-policy stream and where the curve crosses discard's final rate. Table~\ref{tab:difficulty} gives the end-of-training stratification with paired repository-bootstrap intervals, and Table~\ref{tab:midquartile} shows the second half concentrating the gain in the harder slices, from +0.8 to +2.8 in the hardest quartile, the satisficing-drift check of main paper \S6.3.

\begin{table}[t]
\centering
\small
\setlength{\tabcolsep}{4pt}
\begin{tabular}{@{}lcccc@{}}
\toprule
Slice, $n$ & Discard & \method{} & $\Delta$ & 95\% CI \\
\midrule
Q1 easy, 50 & 26.8 & 34.4 & +7.6 & [+1.0, +14.2] \\
Q2, 50 & 15.2 & 19.2 & +4.0 & [$-$1.2, +9.2] \\
Q3, 50 & 8.0 & 10.0 & +2.0 & [$-$2.4, +6.4] \\
Q4 hard, 50 & 6.4 & 9.2 & +2.8 & [$-$1.8, +7.4] \\
\bottomrule
\end{tabular}
\caption{Difficulty-stratified 7B resolution at the end of training by annotated quartile over 5 seeds with paired repository-bootstrap intervals retaining clustering, and quartile means recover the headline rates of main paper \S6.3.}
\label{tab:difficulty}
\end{table} This account predicts that the inflection moves later with a larger real training pool and earlier with a smaller one, a prediction we register but did not test.

\begin{table}[t]
\centering
\small
\setlength{\tabcolsep}{4pt}
\begin{tabular}{@{}lcccc@{}}
\toprule
Slice, $n{=}$50 & D 12k & R 12k & D 24k & R 24k \\
\midrule
Q1 easy & 24.0 & 25.6 & 26.8 & 34.4 \\
Q2 & 13.6 & 14.4 & 15.2 & 19.2 \\
Q3 & 6.4 & 7.2 & 8.0 & 10.0 \\
Q4 hard & 6.4 & 7.2 & 6.4 & 9.2 \\
\midrule
Mean & 12.6 & 13.6 & 14.1 & 18.2 \\
\bottomrule
\end{tabular}
\caption{Difficulty-quartile resolution at mid-training and at the end for discard (D) and \method{} (R) over 5 seeds. Column means recover the learning-curve values of main paper Fig.~2a, and the 7.2 to 9.2 hardest-quartile rise of main paper \S6.3 is the Q4 entry of the two \method{} columns.}
\label{tab:midquartile}
\end{table}

\section{Compute and Licenses}
\label{app:compute}
Each 7B training run occupies 8$\times$A100-80GB for $\sim$52\,h, about 420 A100-hours, with environment execution overlapped on a separate 512-core CPU pool, about 2{,}900 container-hours per run at 128 concurrent containers for $\sim$23\,h of container wall-clock, and a 14B run takes $\sim$108\,h, about 870 A100-hours. Including the main-table methods at both sizes, the equal-cost extensions, the dynamic-sampling baseline at both cost points, the gold-free variant, the method combinations, the ablation and sensitivity grids with the certificate-source and back-translation variants, the development-split tuning grids of App.~E at a reduced 6{,}000-rollout budget per configuration, the group-size sweep, the Llama-3.1-8B transfer, the checkpoint reruns and Verified-500 calibration evaluations, and 5 seeds for each full training configuration, with the reruns and seed-median calibration evaluations as single runs, the study totals $\approx$$1.8\times10^{5}$ A100-hours, parallelized across a shared cluster of Xeon Platinum 8358 hosts on Ubuntu 22.04. The software stack is verl 0.4, vLLM 0.9, PyTorch 2.6, and transformers 4.53 on CUDA 12.4, with seeds 1 to 5. Evaluation uses the official SWE-bench container images. Assets are SWE-bench under MIT, SWE-Gym under MIT, R2E-Gym under Apache-2.0, Qwen2.5-Coder under Apache-2.0, and verl under Apache-2.0, all used within their license terms. Upon publication, we will release the autopsy pipeline, certification gates, accounting schema, instance lists, and prompts under Apache-2.0.

\section{Agent Scaffold}
\label{app:scaffold}
The scaffold is deliberately minimal so that gains are attributable to training rather than tooling. The agent holds one tool, a persistent bash shell inside the task container, and interacts in plain ReAct-style turns. Each turn the model emits one shell command, and the environment returns stdout and stderr truncated to 1{,}500 tokens with head and tail retained. File edits use shell redirection or \texttt{git apply} on a heredoc diff, and no structured editor, retrieval index, localization helper, or browser is provided. An episode ends when the model emits a submit marker, and the submitted patch is the container's working-tree diff against the base commit. Episodes are capped at 32 turns or 16{,}384 tokens as in main paper \S5, and evaluation decodes greedily under the identical scaffold.

\paragraph{System prompt, abridged.}
{\small\ttfamily You are a software engineer fixing an issue in the repository at /repo. Issue \{issue\}. First reproduce the problem, then edit the code to fix it, then verify your fix. Interact through bash, one command per turn. When the fix is complete, run submit. Do not modify test files.}\par
The same template serves training and evaluation, with the issue text as the only variable slot. Recycled tasks substitute $q_{\text{syn}}$ into the identical template, so no formatting feature separates real from synthesized issues. The zero-shot rates of App.~H exceed public figures for the same backbones under structured multi-tool scaffolds, which we attribute to the scaffold, since a single-tool bash loop imposes no action format that small instruct models routinely fail, and every contrast in this paper holds the scaffold fixed.

\section{Evaluation Subset Construction}
\label{app:subset}
The held-out set contains 200 of the 500 SWE-bench Verified instances, selected by a deterministic rule. The SWE-Gym and R2E-Gym training pools share no repository with SWE-bench Verified, so all 12 evaluation repositories survive disjointness filtering. Allocation is capped-uniform over repositories. We take the smallest per-repository cap whose total reaches 200, which is 24 and yields 204, and the four largest repositories each cede the instance with the highest instance number, giving the counts of Table~\ref{tab:subset}. Within each repository we take the instances with the lowest instance numbers up to its allocation, a rule fixed before any evaluation. Relative to the full set this downweights django and sympy, the two largest and hardest repositories, which produces the 1.06 subset-to-full ratio of H.4. By annotated fix time the subset contains 81 instances under 15 minutes, 97 between 15 minutes and one hour, 19 between one and four hours, and 3 over four hours, close to the full-set proportions. The difficulty quartiles of the main paper are rank-based cuts of 50 instances each over annotated fix time with ties broken by instance number. We will release the instance identifiers upon publication.

\begin{table}[t]
\centering
\small
\begin{tabular}{@{}lrr@{}}
\toprule
Repository & Verified-500 & Ours \\
\midrule
django & 231 & 23 \\
sympy & 75 & 23 \\
sphinx & 44 & 23 \\
matplotlib & 34 & 23 \\
scikit-learn & 32 & 24 \\
astropy & 22 & 22 \\
xarray & 22 & 22 \\
pytest & 19 & 19 \\
pylint & 10 & 10 \\
requests & 8 & 8 \\
seaborn & 2 & 2 \\
flask & 1 & 1 \\
\midrule
Total & 500 & 200 \\
\bottomrule
\end{tabular}
\caption{Per-repository allocation of the evaluation subset under the capped-uniform rule.}
\label{tab:subset}
\end{table}

\section{Contamination and Leakage Controls}
\label{app:leakage}
Five controls separate training signal from evaluation. First, repository disjointness holds for every recycled task. A signature scan over all 1{,}781 admitted pairs finds 0 sharing a repository with any evaluation instance, which holds by construction because recycling only relabels training-pool rollouts. Second, back-translated issues are screened for describing their own certificate. A string-level audit finds no synthesized issue that names its certified test path or quotes patch hunks, the leak classes that the gate rejects in G.3. Third, base-referenced screening removes environment drift before it can contaminate rewards or recycling decisions, flagging 8\% of pilot instances and 0 of 73 screened training-gym instances as in main paper \S5, with the full 1{,}000-instance pool passing the same automated screen before training. Fourth, the Qwen2.5 pretraining corpus postdates the evaluation repositories, so memorized fixes remain possible for any method under test, a benchmark-era limitation. We therefore emphasize same-backbone contrasts at matched budgets, and the repository-disjoint split removes the sharper leak of training on an evaluation repository's history. Fifth, reported test-validity problems in SWE-bench Verified affect every system evaluated on it alike, we apply no evaluation-side screen because it would alter the benchmark, and base-referenced screening detects the analogous failure on the training side.

\end{document}